\documentclass[cameraready]{Interspeech27}
\usepackage{comment}

\title{Mean, Attention, Classification Token, or Statistics? Comparing Acoustic Pooling for Automated Speaking Assessment}

\author[affiliation={1}, orcid=0000-0003-2040-9834, ]{Nhan}{Phan}
\author[affiliation={1}, orcid=0000-0001-5278-7974, ]{Mikko}{Kurimo}

\address{
    $^1$ Aalto University, Finland
}

\email{nhan.phan@aalto.fi, mikko.kurimo@aalto.fi}

\keywords{automated speaking assessment, acoustic pooling, statistics pooling, second language speech}

\begin{document}
\maketitle

\begin{abstract}
    Automated speaking assessment (ASA) systems often pool acoustic sequences into compact summaries, but pooling methods have rarely been systematically compared. We compare five operators: mean pooling (M), mean and standard deviation pooling (M-SD), learned-query attention pooling, classification token pooling (CLS), and a hybrid combining CLS with M-SD (CLS-M-SD). We evaluate each over ten random seeds using a content-acoustic scorer (CASA) on English Speak \& Improve (S\&I) 2025 and acoustic-only scorers on English OpenEnded and the Finnish DigiTala corpus.
    
    On S\&I, CLS-M-SD achieves a mean test root mean squared error of 0.363 without handcrafted features, matching the original CASA with these features over the same ten seeds. On OpenEnded, it achieves the best mean fluency correlation while remaining competitive on accuracy and prosody; on Finnish, it remains among the strongest operators. These results support combining learned and statistical summaries as a robust choice for ASA.
\end{abstract}

\section{Introduction}

Automated speaking assessment (ASA) aims to estimate second-language (L2) learners' speaking proficiency from spoken responses~\cite{zechner_ASA_L2_2009a, dejong_Assessing_L2_Speaking_2023}. Unlike automatic speech recognition (ASR), which predicts sequences of linguistic tokens, ASA typically produces scores for entire responses or speaking sessions. Speech encoders nevertheless produce long sequences of frame-level acoustic representations, which many ASA systems summarize to enable efficient downstream processing \cite{banno_ASA_w2v2_2022}. 

The publicly released Speak \& Improve (S\&I) Corpus 2025~\cite{qian_SpeakImproveChallenge_2025,knill_SpeakImprove2025} has supported several recent ASA systems with different approaches to acoustic summarization. Phan et al.~\cite{phanOneWhisperGrade2025} proposed a Whisper-small-based \cite{radford_whisper2023} scorer that averages frame representations within audio chunks before aggregating them across a speaking session. Cai et al.~\cite{caiTeamPerezososASR2025} combined mean and standard deviation pooling of adapted Whisper representations with text-based graders and handcrafted features (HF). Lin et al.~\cite{linSessionLevelSpokenLanguage2026} used temporal mean pooling to derive an acoustic proficiency prior from Whisper, which complements a Phi-4 multimodal model performing session-level assessment. More recently, the LOPA framework~\cite{lin_LOPA_2026} employed attention-based temporal pooling following multi-layer feature fusion, including an ablation against mean pooling.

Among the ASA systems developed for S\&I, Content-Acoustic Speaking Assessment (CASA)~\cite{phan_casa_2026} is particularly relevant to our study. CASA combines a Whisper-medium acoustic encoder with a large language model (LLM) to assess speaking proficiency using both acoustic and linguistic information. Its acoustic branch uses a learned classification token (CLS) to summarize contextualized frame representations after a trainable Transformer aggregator. CASA also provides publicly available source code, making it a suitable foundation for controlled comparisons of pooling methods.

Beyond S\&I, which provides holistic proficiency ratings, the recently released OpenEnded corpus~\cite{chen_OpenEnded_2026} supports multidimensional assessment of spontaneous English speech. Its VoxPA baseline uses learned-query multi-head attention pooling to summarize speech representations for accuracy, fluency, and prosody prediction. Together, these studies illustrate the variety of acoustic pooling strategies used in ASA.

Despite the variety of pooling methods used in ASA, their relative effectiveness remains insufficiently investigated. Existing studies primarily focus on overall model architectures, with pooling often treated as an implementation detail or examined through limited ablations. Comparisons across published systems cannot isolate the effect of pooling because their encoders, training procedures, and prediction heads also differ. Furthermore, performance variation across training runs complicates conclusions drawn from individual experiments~\cite{reimers_seeds_2017}.

To address this gap, we systematically compare five acoustic pooling operators: M, M-SD, learned-query attention pooling (Att), CLS, and CLS-M-SD. Building on the publicly released CASA architecture, we evaluate these operators on S\&I using a content-acoustic scorer, on OpenEnded using an acoustic-only scorer, and on DigiTala~\cite{mikko_digitala_slate23}, a Finnish L2 corpus focusing on fluency and pronunciation. The DigiTala corpus extends our evaluation beyond English, using rater-adjusted reference scores estimated through many-facet Rasch measurement (MFRM)~\cite{linacre_MFRM_2002} to account for differences in rater severity.

Our main contributions are:
\begin{itemize}
    \item A controlled comparison of five acoustic pooling operators across three L2 ASA corpora, covering holistic and multidimensional speaking assessment, with ten random seeds per configuration.
    \item An investigation of hybrid pooling through CLS-M-SD, which combines a learned CLS token with mean and standard deviation pooling. This approach performs among the best across the evaluated tasks and matches the original CASA's performance on S\&I without handcrafted features.
\end{itemize}

The code, experimental configurations, and results are publicly available at
\ifcameraready
\url{https://github.com/aalto-speech/asa-acoustic-pooling}.
\else
[THE REPO LINK IS HIDDEN FOR ANONYMOUS REVIEW].
\fi

\section{Datasets}
\label{sec:dataset}

\begin{figure*}[t]
  \centering
  \includegraphics[width=\linewidth]{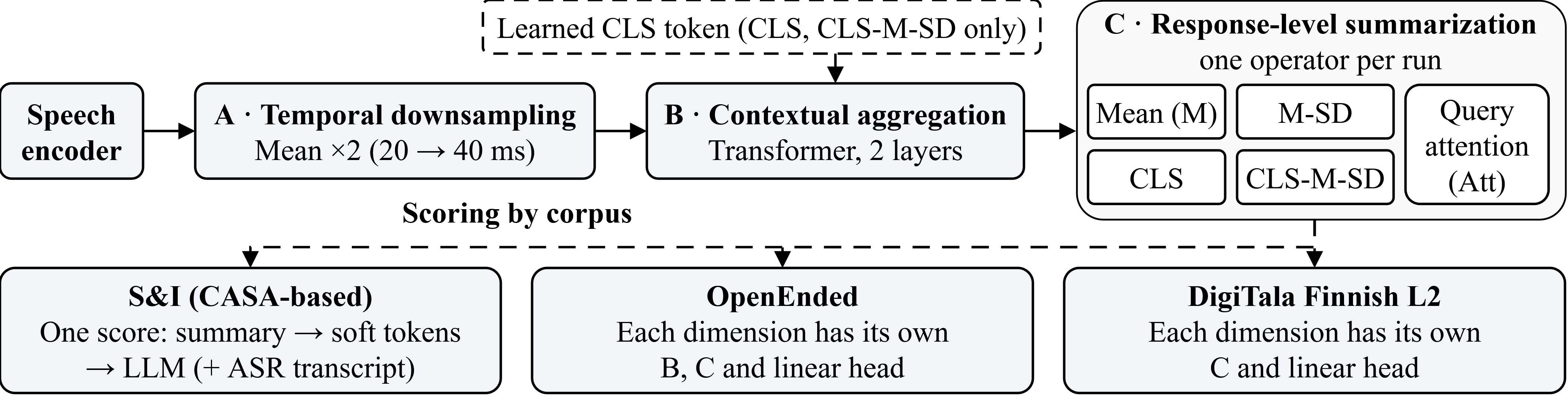}
  \caption{Overview of the acoustic processing pipeline:
  (A) temporal downsampling, (B) contextual aggregation,
  and (C) response-level summarization.
  Our main experiments compare five summarization operators
  in (C), while keeping (A) and (B) fixed.}
  \label{fig:pipeline}
\end{figure*}

\textbf{The S\&I Corpus 2025}~\cite{knill_SpeakImprove2025} contains approximately 315 hours of spontaneous L2 English speech from four speaking-test parts, divided into training, development, and test sets. Each part was rated by a human assessor and assigned a holistic proficiency score aligned with the CEFR 2001 scale~\cite{CEFR_2001}, ranging from 2.0 (A2) to 5.5 (C1+) in increments of 0.5. The overall score is the arithmetic mean of the four part scores. However, the corpus provides only holistic proficiency scores, without separate ratings for acoustic-related dimensions such as fluency and pronunciation. Although CASA~\cite{phan_casa_2026} incorporates both acoustic and linguistic information, its performance on S\&I cannot directly establish how well acoustic pooling methods capture these individual dimensions.

To address this limitation, we additionally use \textbf{the OpenEnded corpus}~\cite{chen_OpenEnded_2026}, which contains spontaneous English speech from native Mandarin speakers. Unlike S\&I, OpenEnded provides utterance-level ratings for three dimensions: accuracy, fluency, and prosody, on a scale from 1 to 5. Accuracy covers pronunciation, grammar, and vocabulary, while fluency and prosody assess aspects of speech delivery. The corpus contains 9,782 recordings, including 6,109 training and 2,673 development recordings pseudo-labeled using the audio language model Gemini 2.0 Flash. The remaining 1,000 recordings form a test set, with each recording assessed by three human raters. We evaluate all three dimensions in our pooling comparison.

Although OpenEnded provides dimension-specific scores, its training and development labels are automatically generated. We therefore additionally use \textbf{DigiTala}, a corpus of spontaneous L2 Finnish speech with human ratings throughout~\cite{digitala_spring2021, digitala_autumn2021, digitala_yki_en}, available for academic research. Most recordings were assessed by at least two qualified human raters for overall proficiency and five analytic dimensions: fluency, pronunciation, task completion, grammatical accuracy, and vocabulary range. We conducted separate MFRM analyses for each dimension and overall proficiency, with speaker, task, and rater as facets, adjusting for rater severity. We focus on fluency and pronunciation, rated from 0 to 4~\cite{anna_digitala_rubrics, al-ghezi_ASA2023a}. We retain 2,560 spontaneous recordings (24.5 hours) from 473 speakers, excluding read-aloud tasks. The original DigiTala benchmark uses four-fold cross-validation on the Spring and Autumn subsets~\cite{mikko_digitala_slate23}. In this study, we additionally include the YKI subset~\cite{digitala_yki_en} and use a fixed speaker-disjoint split into training (1,789 recordings, 331 speakers), development (257, 48), and test (514, 94) sets, balanced for proficiency, data subset, and task type. Given the additional data and different evaluation protocol, our results are not directly comparable with those of previous DigiTala studies~\cite{mikko_digitala_slate23, al-ghezi_ASA2023a}.

\section{Methods}
\label{sec:methods}

Figure~\ref{fig:pipeline} illustrates the acoustic processing pipeline, consisting of three stages: (A) temporal downsampling, (B) contextual aggregation, and (C) response-level summarization. Following CASA~\cite{phan_casa_2026}, we average consecutive 20-ms frame representations to obtain a 40-ms frame spacing in A and use a two-layer Transformer~\cite{vaswaniAttentionAllYou2017} aggregator in B.

For stage C, we consider five operators: mean pooling (M), mean and standard deviation pooling (M-SD), learned-query attention pooling (Att)~\cite{lee_settransformer_2019}, CLS token pooling (CLS), and the combination of CLS and M-SD (CLS-M-SD). M averages the frame representations over time, and M-SD concatenates this mean with their per-dimension standard deviation, as in statistics pooling for speaker embeddings~\cite{snyder_stats_speakerID2017} and ASA~\cite{caiTeamPerezososASR2025}. Inspired by Set Transformer~\cite{lee_settransformer_2019}, Att applies eight-head cross-attention with a single learned query over the aggregator outputs. For CLS-based methods, a learned CLS token is prepended to the frame sequence before the Transformer aggregator, following BERT~\cite{devlin_BERT2019}. The CLS token, after attending to all frames in the aggregator, serves as the response-level summary. In CLS-M-SD, it is concatenated with the M-SD summary of the frames. Trainable parameter counts are similar across operators, with Att tending to be the largest.

We propose \textbf{CLS-M-SD} to address a limitation of the original CASA~\cite{phan_casa_2026}, where three HF (duration, silence ratio, and speech rate), computed as in its released code, are provided directly to the LLM, bypassing the acoustic summary. These HF may obscure the contribution of acoustic pooling to the final prediction. By incorporating statistical information directly into the acoustic summary, we investigate whether CLS-M-SD can maintain CASA's performance without relying on HF.

\section{Experiments}
\label{sec:experiments}

Our main experiments compare five summarization operators C while keeping A and B fixed and excluding HF. We additionally explore alternative settings for A and B on S\&I. With CLS-M-SD, we separately evaluate the effects of removing temporal downsampling and varying the Transformer depth from one to three layers. We also evaluate M, M-SD, and Att on the downsampled encoder representations without a contextual aggregator, since CLS-based methods require a Transformer aggregator. 

To accommodate the different assessment tasks, we use corpus-specific scoring architectures. For \textbf{S\&I}, we follow CASA, where the acoustic summary is projected into soft tokens for an LLM that also receives the ASR transcript and predicts holistic proficiency.

For \textbf{OpenEnded}, we adopt the dimension-specific scoring setup of VoxPA~\cite{chen_OpenEnded_2026} while retaining our main acoustic pipeline for consistency across corpora. The Whisper-medium encoder with LoRA~\cite{hu2022lora}, together with temporal downsampling, is shared across dimensions, while each dimension has its own Transformer aggregator, summarization operator, and linear prediction head. Our model processes up to four 30-second segments per recording, which is sufficient to cover the full duration of all recordings in the corpus. The Transformer aggregator also enables CLS-based pooling, which VoxPA's original architecture cannot directly support. To examine pooling within VoxPA's architecture, we adapt its attention module to perform self-attention over the CLS token and frame representations, and compare CLS-M-SD against its original attention pooling. However, VoxPA applies dropout (0.3) directly before pooling, which inflates the standard deviation of frame representations during training and affects statistics-based pooling. We therefore also evaluate both methods with this dropout removed. Our main pipeline applies dropout (0.1) within the Transformer aggregator rather than directly before summarization.

For the \textbf{DigiTala corpus}, the Transformer aggregator is shared across dimensions, followed by separate summarization operators and linear prediction heads. Our model processes up to five 30-second segments per recording, covering the full duration of all DigiTala recordings. For this corpus, our pooling comparison focuses on fluency and pronunciation. 

Each training configuration is repeated with 10 distinct random seeds, following the training, development, and test splits described for each corpus. For each run, we select the checkpoint with the best development performance and evaluate it on the test set. We use root mean squared error (RMSE) for S\&I and DigiTala, and Pearson correlation coefficient (PCC) for OpenEnded. For each metric, we report the mean across the 10 runs and its 95\% confidence interval (CI), calculated using Student's $t$-distribution.

\section{Results}
\label{sec:results}

\begin{table}[t]
  \caption{S\&I test RMSE over 10 distinct seeds (lower is better). CASA uses CLS together with its HF; the other two use none.}
  \label{tab:handcrafted}
  \centering
  \footnotesize
  \setlength{\tabcolsep}{4pt}
  \begin{tabular}{lccc}
    \toprule
     & \textbf{CASA} & \multicolumn{2}{c}{\textbf{Without HF}} \\
    \cmidrule(lr){3-4}
    \textbf{} & \textbf{CLS + HF} & \textbf{CLS} & \textbf{CLS-M-SD} \\
    \midrule
    Mean    & \textbf{0.363} & 0.370 & \textbf{0.363} \\
    95\% CI & [0.359, 0.367] & [0.361, 0.379] & [0.360, 0.366] \\
    \bottomrule
  \end{tabular}
\end{table}

\begin{table*}[ht!]
  \caption{S\&I test RMSE over 10 distinct seeds (lower is better). The reference is CLS-M-SD with temporal downsampling to 40\,ms frames (A) and a two-layer Transformer aggregator (B); each other column changes one of them. Without an aggregator, CLS-based operators are undefined, so M, M-SD and Att are used.}
  \label{tab:sensitivity}
  \centering
  \setlength{\tabcolsep}{4pt}
  \begin{tabular}{lccccccc}
    \toprule
     & \textbf{Reference} & \textbf{(A)} & \multicolumn{2}{c}{\textbf{(B) Contextual aggregation}} & \multicolumn{3}{c}{\textbf{(B) No aggregator}} \\
    \cmidrule(lr){3-3} \cmidrule(lr){4-5} \cmidrule(lr){6-8}
     & \textbf{CLS-M-SD} & \textbf{20\,ms} & \textbf{1 layer} & \textbf{3 layers} & \textbf{M} & \textbf{M-SD} & \textbf{Att} \\
    \midrule
    Mean    & \textbf{0.363} & 0.365 & 0.370 & 0.367 & 0.367 & 0.368 & 0.380 \\
    95\% CI & [0.360, 0.366] & [0.362, 0.367] & [0.366, 0.373] & [0.363, 0.370] & [0.359, 0.374] & [0.363, 0.372] & [0.372, 0.389] \\
    \bottomrule
  \end{tabular}
\end{table*}

\begin{table*}[t]
  \caption{Test results of each summarization operator (C) over 10 distinct seeds. All operators use temporal downsampling to 40\,ms frames (A) and a two-layer Transformer aggregator (B); S\&I uses no HF. The best mean in each row is in bold.}
  \label{tab:summary}
  \centering
  \setlength{\tabcolsep}{4pt}
  \begin{tabular}{llccccc}
    \toprule
     & & \textbf{Reference} & \multicolumn{4}{c}{\textbf{(C) Summarization}} \\
    \cmidrule(lr){4-7}
     & & \textbf{CLS-M-SD} & \textbf{M} & \textbf{M-SD} & \textbf{Att} & \textbf{CLS} \\
    \midrule
    S\&I (RMSE $\downarrow$) & Mean & \textbf{0.363} & 0.371 & 0.370 & 0.378 & 0.370 \\
     & 95\% CI & [0.360, 0.366] & [0.365, 0.376] & [0.362, 0.377] & [0.369, 0.388] & [0.361, 0.379] \\
    \midrule
    \multicolumn{7}{l}{\textit{OpenEnded (PCC $\uparrow$)}} \\
    \quad Accuracy & Mean & 0.557 & 0.540 & 0.548 & 0.544 & \textbf{0.558} \\
     & 95\% CI & [0.541, 0.573] & [0.529, 0.552] & [0.538, 0.559] & [0.535, 0.552] & [0.547, 0.569] \\
    \addlinespace
    \quad Fluency & Mean & \textbf{0.702} & 0.690 & 0.691 & 0.690 & 0.694 \\
     & 95\% CI & [0.693, 0.710] & [0.681, 0.699] & [0.681, 0.700] & [0.684, 0.696] & [0.685, 0.704] \\
    \addlinespace
    \quad Prosody & Mean & \textbf{0.562} & 0.558 & 0.557 & 0.553 & \textbf{0.562} \\
     & 95\% CI & [0.555, 0.570] & [0.546, 0.569] & [0.549, 0.565] & [0.549, 0.557] & [0.551, 0.572] \\
    \midrule
    \multicolumn{7}{l}{\textit{DigiTala Finnish L2 (RMSE $\downarrow$)}} \\
    \quad Fluency & Mean & 0.337 & 0.344 & 0.347 & 0.349 & \textbf{0.336} \\
     & 95\% CI & [0.331, 0.344] & [0.340, 0.348] & [0.342, 0.353] & [0.338, 0.359] & [0.333, 0.339] \\
    \addlinespace
    \quad Pronunciation & Mean & \textbf{0.294} & 0.296 & 0.305 & 0.310 & \textbf{0.294} \\
     & 95\% CI & [0.287, 0.301] & [0.291, 0.301] & [0.299, 0.311] & [0.305, 0.315] & [0.289, 0.299] \\
    \bottomrule
  \end{tabular}
\end{table*}

\subsection{S\&I 2025 corpus}

Table~\ref{tab:handcrafted} compares CASA with and without HF on S\&I. Without HF, CLS-M-SD achieves a mean RMSE of 0.363, matching the original CASA with HF, compared with 0.370 for CLS alone. In three of ten runs, CLS-M-SD achieves an RMSE of 0.360 or lower, comparable to state-of-the-art S\&I systems~\cite{linSessionLevelSpokenLanguage2026,phan_casa_2026}. One possible explanation is that the mean and standard deviation of contextualized acoustic representations may capture temporal cues associated with L2 fluency, such as pauses and speech rate~\cite{cucchiarini_L2_fluency_ASR_2000}, reducing the need to supply these features explicitly.

Table~\ref{tab:sensitivity} explores how different \textbf{temporal downsampling (A) and contextual aggregation (B)} settings affect ASA performance. Unlike ASR or mispronunciation detection, which require fine-grained phonetic information, ASA evaluates speech over longer responses, where cues such as pausing, rhythm, and speaking rate are important. Averaging adjacent frames to 40\,ms may therefore help suppress unnecessary short-term variation while preserving information relevant to holistic assessment. Consistent with this hypothesis, removing downsampling slightly increases mean RMSE from 0.363 to 0.365. For contextual aggregation (B), Whisper encodes each 30\,s chunk independently, while the Transformer aggregator enables contextualization across chunks. With one layer, the CLS token attends to the downsampled encoder representations, whereas two layers allow it to attend to frame representations already contextualized across chunks. This additional interaction may explain why two layers performed better. Increasing the depth to three layers did not yield further improvement, supporting the use of two layers in our main experiments.

Without contextual aggregation (B), all three operators (M, M-SD and Att) yield higher mean RMSE than the CLS-M-SD reference. Since CLS-based operators require the Transformer aggregator, this comparison cannot separate the absence of contextual aggregation from the absence of the CLS token. Comparing each operator with its two-layer counterpart in Table~\ref{tab:summary} separates the two: M, M-SD and Att reach 0.371, 0.370 and 0.378 with the aggregator, and 0.367, 0.368 and 0.380 without it, so the aggregator does not measurably improve these operators by itself. Its role is to enable CLS-M-SD, which achieves the lowest mean RMSE among the tested configurations.

\subsection{OpenEnded corpus}
Table~\ref{tab:summary} shows that CLS-M-SD achieves the highest mean PCC for fluency and performs comparably to CLS on accuracy and prosody. Combining CLS with the mean and standard deviation of frame representations may capture complementary information related to the temporal characteristics of speech. For reference, VoxPA trained on OpenEnded achieves PCCs of 0.506, 0.699, and 0.464 for accuracy, fluency, and prosody, respectively~\cite{chen_OpenEnded_2026}. All five operators achieve higher mean PCCs for accuracy and prosody, whereas only CLS-M-SD does so for fluency. CLS-M-SD also outperforms this baseline on all three dimensions simultaneously in six of ten runs, compared with at most three runs for any other operator.

The results in Table~\ref{tab:summary} are obtained with our main architecture. To examine whether CLS-M-SD also works in a different architecture, we retrained VoxPA using its original setup, processing each recording in 15-second segments: a frozen Whisper-large-v3 encoder, no temporal downsampling, and no separate Transformer aggregator. Since VoxPA has no layer that mixes frames before pooling, we replace its attention-pooling module with one self-attention layer of comparable size over the CLS token and frame representations, followed by CLS-M-SD. We evaluate three configurations: VoxPA's original attention pooling with dropout (0.3) before pooling, attention pooling without this dropout, and CLS-M-SD without dropout. For accuracy, fluency, and prosody, respectively, the original VoxPA achieves mean PCCs of 0.514/0.713/0.444, attention pooling without dropout achieves 0.520/0.716/0.454, and CLS-M-SD without dropout achieves 0.526/0.717/0.456. CLS-M-SD thus achieves a slightly higher mean PCC than attention pooling under the same no-dropout setting.

\subsection{DigiTala Finnish L2 corpus}
Table~\ref{tab:summary} shows that CLS-based operators achieve the lowest mean RMSE on both DigiTala dimensions. CLS and CLS-M-SD perform comparably, with mean RMSEs of 0.336 and 0.337 for fluency, respectively, and 0.294 for both on pronunciation.

\section{Discussion and limitations}

Although performance differences between pooling operators are relatively small, our systems already achieve performance comparable to state-of-the-art systems on S\&I and OpenEnded (Section~\ref{sec:results}), making substantial further improvements challenging. Moreover, our main experiments deliberately retain the same scoring architecture within each corpus to isolate the contribution of pooling. Since Whisper and the Transformer aggregator already contextualize acoustic representations before pooling, even simple operators such as mean pooling may retain proficiency-related information from across the response. This may partly explain the small performance differences.

Nevertheless, CLS-M-SD achieves better mean performance than M, M-SD, and Att across all six assessment targets. Although its improvements over CLS alone are modest, computing the mean and standard deviation requires no trainable parameters (the wider acoustic summary does, however, increase the parameter count in subsequent layers). Given its consistently competitive performance and ability to maintain CASA's performance without HF, CLS-M-SD offers a practical choice for ASA.

Our experiments use 10 distinct random seeds per configuration, but more runs would provide stronger evidence for small performance differences between pooling operators. For example, Reimers and Gurevych~\cite{reimers_seeds_2017} used 41 and 86 runs to compare named entity recognition systems. Conducting a comparable number of runs across our five pooling operators and three corpora is beyond our computational capacity.

Our experiments mainly build on two competitive ASA systems, CASA for S\&I and VoxPA for OpenEnded. To our knowledge, no other competitive systems on these corpora have publicly available implementations suitable for controlled pooling comparisons. This lack of available implementations, which is outside our control, limits the generalizability of our results to other architectures.

\section{Conclusion}
\label{sec:conclusion}

We systematically compared five acoustic summarization operators for automated speaking assessment across three L2 speech corpora, using both content-acoustic and acoustic-only scoring architectures. Experiments across ten distinct random seeds show that CLS-M-SD, which combines a learned CLS token with mean and standard deviation pooling, consistently performs among the best operators. On S\&I, CLS-M-SD achieves the lowest mean RMSE among the configurations without handcrafted features, matching the performance of the original CASA with these features. On OpenEnded, it achieves the best fluency performance while remaining competitive on accuracy and prosody. On Finnish, CLS-M-SD and CLS perform comparably and achieve the lowest mean RMSE. Overall, these findings suggest that combining learned and statistical representations is an effective and robust approach to acoustic summarization for ASA. Future work will explore integrating CLS-M-SD with linguistic content features to support more comprehensive, multidimensional speaking assessment.

\ifcameraready
\section{Acknowledgments}

This work was supported by the Research Council of Finland through projects 365233 ``DigiTala in Action -- Automatic Speaking Assessment Supporting Integration'' and 355587 ``Automatic Assessment of Spoken Interaction in Second Language''. Computational resources were provided by Aalto ScienceIT.
\fi

\section{Generative AI Use Disclosure}

ChatGPT (OpenAI) and Claude (Anthropic) were used to assist with manuscript editing and language polishing, as well as coding and debugging. All AI-assisted content and code were reviewed and verified by the authors, who take full responsibility for the work.

\bibliographystyle{IEEEtran}
\bibliography{mybib}

\end{document}